\documentclass[letterpaper,journal]{IEEEtran}
\usepackage[T1]{fontenc}
\usepackage[utf8]{inputenc}
\usepackage{cite}
\usepackage{microtype}
\usepackage{amsmath,amssymb,amsthm,bm}
\usepackage{mathtools}
\usepackage{graphicx}
\usepackage{booktabs,tabularx,array}
\usepackage{multirow,colortbl,arydshln}
\usepackage[linesnumbered,ruled,vlined]{algorithm2e}
\SetKwInOut{Input}{Input}
\SetKwInOut{Output}{Output}
\SetKwInOut{Data}{Data}
\SetKw{Return}{return}
\SetKwComment{Comment}{$\triangleright$ }{}
\SetCommentSty{textnormal}
\SetFuncSty{texttt}
\SetAlFnt{\small}
\DontPrintSemicolon
\usepackage{url}
\usepackage{tikz}
\usetikzlibrary{arrows.meta,positioning,calc}
\usepackage{stfloats,placeins,balance,capt-of,needspace}

\usepackage[colorlinks=true,linkcolor=blue,citecolor=blue,urlcolor=blue]{hyperref}

\newtheorem{proposition}{Proposition}

\DeclareMathOperator{\clip}{clip}
\newcommand{\R}{\mathbb{R}}

\newcommand{\free}{X_{\mathrm{free}}}
\newcommand{\obs}{X_{\mathrm{obs}}}

\DeclareMathOperator{\sigm}{sigm}
\begin{document}
\bstctlcite{FLITshowauthors}
\setlength{\parfillskip}{0pt plus .32\columnwidth}
\title{\fontsize{21}{25}\selectfont Duo-Branch Fuzzy System via DDPG with Shared Rewards \\ for Batch and Neighbor Decisions in Motion Planning}
\author{Liding Zhang$^{1,2}$, Jiawen Hu$^{1}$, Teng Sun$^{1*}$, Fan Wu$^{1}$, Zhenshan Bing$^{3,2}$, \\Jian Huang$^{4}$, Zhonghua Miao$^{1}$, and Alois Knoll$^{2}$, \emph{Life Fellow, IEEE}%
\thanks{$^{1}$L. Zhang, J. Hu, T. Sun, F. Wu, and Z. Miao are with the School of Mechatronics Engineering and Automation, Shanghai University, China}%
\thanks{$^{2}$L. Zhang, Z. Bing, and A. Knoll are with the School of Computation, Information and Technology, Technical University of Munich, Germany.}%
\thanks{$^{3}$Z. Bing is also with the School of Intelligence Science and Technology, Nanjing University (Suzhou Campus), China.}%
\thanks{$^{4}$J. Huang is with the School of Artificial Intelligence and Automation, Huazhong University of Science and Technology (HUST), China}%
\thanks{Corresponding author: Teng Sun (Email: sunny315@shu.edu.cn)}%
}
\maketitle
\begin{abstract}
Robot motion planning often involves searching high-dimensional, continuous configuration spaces. Popular informed planners such as Batch Informed Trees (BIT*) build graphs from batches of sampled states to prioritize candidate connections. However, valid states are hard to sample in narrow passages, and standard rules for batch size and neighbor count ignore where samples lie in obstacles, even though those samples provide problem-specific information about obstacles. This article introduces Fuzzy Learning Informed Trees (FLIT*), which uses a duo-branch Takagi--Sugeno--Kang fuzzy system to adapt the batch size and neighbor count from global and local invalid-sample ratios and a clipped proxy for the informed set's Lebesgue measure. Moreover, FLIT* trains both actors with deep deterministic policy gradient (DDPG), using separate critics and shared path-cost rewards discounted from each actor's decision time. This design helps the search find feasible paths sooner and refine them within the planning budget while maintaining high success rates in confined environments. Through simulations and real-world experiments, we show that FLIT* achieves the lowest median time to the initial path and the lowest median final path cost among the tested planners on 12 tasks in dimensions ranging from $\mathbb{R}^4$ to $\mathbb{R}^{16}$. We also validate FLIT* on two real-world robot manipulation tasks. A website showcasing our method and experimental results is available at: \url{https://robotzld-lab.github.io/FLIT-DuoFuzzy/}
\end{abstract}
\markboth{IEEE Transactions on Fuzzy Systems}{Zhang et al.: Duo-Branch Fuzzy System via DDPG with Shared Rewards}
\section*{Nomenclature}
\begingroup
\fontsize{9}{10.2}\selectfont\raggedright
\begin{list}{}{%
  \setlength{\labelwidth}{67pt}%
  \setlength{\labelsep}{6pt}%
  \setlength{\leftmargin}{73pt}%
  \setlength{\rightmargin}{0pt}%
  \setlength{\itemsep}{1pt}%
  \setlength{\parsep}{0pt}%
  \setlength{\topsep}{4pt}%
  \renewcommand{\makelabel}[1]{#1\hfil}}
\item[\textit{Symbol}] \textit{Description}
\item[$X_\tau,\ d_\tau$] Task configuration domain and dimension.
\item[$x_s,\ x_g,\ x_q$] Start, goal, and query configurations.
\item[$P,\ c(P)$] Current best path and its cost.
\item[$S^+,\ S^-$] Retained valid and invalid sample records.
\item[$\phi(V,U;b)$] Invalid-sample ratio with fallback value $b$.
\item[$q,\ r$] Adjusted sample count and local radius.
\item[$V_X,\ \zeta_d$] Volumes of the domain and the unit $d$-ball.
\item[$n_P$] Number of states on the current best path.
\item[$G$] Global invalid-sample ratio.
\item[$L^B,\ L^K$] Invalid batch and neighbor ratios.
\item[$I$] Clipped proxy for the informed-set volume.
\item[$o^h=(G,L^h,I)$] Observation for branch $h\in\{B,K\}$.
\item[$\pi_\Theta,\ \pi_B,\ \pi_K$] FLIT* controller, B-Net, and K-Net.
\item[$\Theta=(\theta_B,\theta_K)$] Trainable parameters of the controller.
\item[$B_0,\ B$] Initial and adaptive batch sizes.
\item[$a_d,\ n_{\rm avail}$] Neighbor coefficient and available vertex count.
\item[$\psi_K,\ K_{\rm req}$] Neighbor multiplier and requested count.
\item[$\mu^h_{jk}$] Gaussian membership for input $j$, label $k$.
\item[$m^h_{jk},\ \sigma^h_{jk}$] Gaussian center and positive width.
\item[$f_r^h,\ w_r^h$] Firing strength and normalized weight of rule $r$.
\item[$z_r^h$] TSK rule output (consequent) for rule $r$.
\item[$H,\ \tau_{1/2},\ D(t)$] Training horizon, half-life, and time discount.
\item[$r_\nu,\ R(s,u)$] Path-event and discounted interval rewards.
\item[$Q_h$] Action-value function for branch $h$.
\item[$\mathcal R(\omega),\ J(\Theta)$] Discounted rollout return and its expectation.
\end{list}
\endgroup

\IEEEtriggeratref{44}
\vspace{-6pt}
\section{Introduction}
\IEEEPARstart{R}{obot} motion planning aims to find a collision-free path connecting a start configuration to a goal configuration.
For a robot manipulator, the search takes place in a configuration space (C-space) whose dimension grows with the number of independent joints~\cite{orthey2024comparative}.
A robotic manipulator can reach the same end-effector pose in many configurations, but its motion must still satisfy physical constraints~\cite{li2026adaptive}.
Finding motions that satisfy physical constraints is often computationally expensive, especially in high-dimensional configuration spaces~\cite{zhang2025review}.
In constrained kinematic planning, event-triggered updates help reduce the computational cost of fuzzy neural solvers~\cite{kong2024predefined}.
In sampling-based motion planning, collision checking often accounts for a substantial portion of the computational cost~\cite{bohlin2000lazy}.
Many sampling-based planners search a random geometric graph (RGG)~\cite{penrose2003rgg}. Sampled configurations form vertices, and pairs of nearby vertices define candidate edges.
Identifying these pairs requires nearest-neighbor queries. In experiments with BatchRRT, nearest-neighbor search accounted for the largest fraction of the planning time after GPU acceleration reduced the cost of collision checking~\cite{liu2026batchrrt}.

Given limited planning time, a planner must quickly find an initial feasible path for subsequent optimization~\cite{gammell2021optimal}.
Efficient planning therefore requires a balance between exploration and exploitation~\cite{jia2025harmonized}.
In batch-based search, the batch size determines the number of valid samples added to the graph at each refinement, whereas the neighbor count limits the set of candidate connections at each vertex expansion~\cite{gammell2020batch}.
The local distribution of obstacles affects these two decisions differently.
The low probability of sampling valid configurations within a narrow passage often necessitates additional sampling attempts~\cite{sun2005narrow}.
Nearby vertices may also lie on opposite sides of an obstacle. Increasing the neighbor count may therefore incur additional collision checks with little improvement in connectivity~\cite{dellin2016lazy}.
Just-in-Time Informed Trees (JIT*) addresses these constraints by adjusting the sampling density in bottleneck regions and refining edge connectivity during the search~\cite{cai2025jit}.

Sample validity provides local information about the distribution of obstacles in C-space.
In the probabilistic roadmap (PRM) framework, obstacle-based sampling places configurations near obstacle boundaries~\cite{amato1998obprm}.
Gaussian and bridge-test samplers use collision information to locate free states near boundaries or within narrow passages~\cite{boor1999gaussian,sun2005narrow}.
For manipulators in narrow spaces, HG-Informed-RRT* biases the initial sampling distribution toward a reference path and exploits path features to guide subsequent sampling~\cite{tan2026hg}.
In this work, we employ global and local invalid-sample ratios to adapt the batch size and neighbor count to the obstacle distribution.

\subsection{Related Work}
Dijkstra's algorithm finds shortest paths in graphs with nonnegative edge costs~\cite{dijkstra1959note}.
A* uses a heuristic estimate of the cost to the goal to guide the search~\cite{hart1968astar}, and Anytime Repairing A* reuses previous search results as it tightens the solution bound~\cite{likhachev2003ara}.
For grid-based planning, a resolution of $m$ positions per coordinate requires $m^d$ vertices in $d$ dimensions.
A coarser grid may miss narrow passages and yield a suboptimal path.

Rapidly-exploring Random Trees (RRT), Expansive Space Trees (EST), and PRM build trees or roadmaps directly from sampled configurations~\cite{lavalle1998rrt,hsu1997expansive,kavraki1996roadmaps}.
RRT-Connect (\mbox{RRT-C}) seeks an initial path by growing two trees toward each other from the start and goal regions~\cite{kuffner2000connect}.
AORRTC extends RRT-Connect to a cost-augmented search space and progressively tightens the solution cost bound to achieve almost-sure asymptotic optimality~\cite{wilson2025aorrtc}.

RRT* rewires its tree when a new sample offers a lower-cost path to a nearby vertex.
RGG theory relates the connectivity required by RRT* and PRM* to sample density~\cite{karaman2011sampling}.
To reduce the computational cost of edge validation, lazy search methods defer collision checks.
Lazy PRM postpones validation until a vertex or edge appears on a candidate path~\cite{bohlin2000lazy}. Lazy Shortest Path employs an edge selector to determine the order of collision checks along the candidate path~\cite{dellin2016lazy}.

The cost of an initial feasible path provides an upper bound on the optimal path cost.
Informed RRT* utilizes this bound to sample a prolate hyperspheroid containing every state through which a shorter Euclidean path could pass~\cite{gammell2018informed}.
The greedy informed set uses the largest heuristic cost along the current best path to concentrate samples further~\cite{kyaw2022greedy}.
Guided Incremental Local Densification (GuILD) utilizes a selected vertex to draw additional samples from local subsets of the informed set~\cite{scalise2023guild}.
Multi-Sets Trees (MST*) extends local densification to the initial search by constructing multiple subsets from estimated solution costs. During path optimization, selected vertices define the subsets for further sampling~\cite{zhang2025mst}.

Batch-based planners differ in the order of graph search and the frequency of graph refinement.
Fast Marching Tree (FMT*) grows a tree in cost-to-come order over a fixed batch~\cite{janson2015fmt}.
Xu et al.~\cite{xu2026ihbfmt} propose IHBFMT*, which combines bidirectional heuristic search with informed sampling and reuses previous search results for path optimization.
Batch Informed Trees (BIT*) orders candidate edges by a lower bound on path cost~\cite{gammell2020batch}.
Advanced BIT* (ABIT*) applies inflation and truncation to balance search within a batch against refinement of the graph~\cite{strub2020abit}.
Flexible Informed Trees (FIT*) selects the batch size from the configuration dimension and informed-set volume~\cite{Zhang2024adaptive}.

For a given batch, the order of edge evaluation influences the computational effort required to identify a feasible path.
Adaptively Informed Trees (AIT*) utilizes a reverse search to guide forward expansion~\cite{strub2020ait}, and Effort Informed Trees (EIT*) also estimates the effort~of edge validation~\cite{strub2022adaptively}.
Direction Informed Trees (DIT*) employs a directional filter for neighbor selection and a direction cost heuristic for edge evaluation~\cite{zhang2025dit}.
Bidirectional Lazy Informed Trees (BLIT*) integrates incremental bidirectional heuristic search with lazy edge evaluation to concentrate collision checks near obstacles~\cite{wang2025blit}.

Learning-based methods have also been applied to sampling and heuristic design.
Ichter et al.~\cite{ichter2018sampling} learn a sampling distribution from demonstrations.
Motion Planning Networks employ a neural network to generate path proposals alongside a classical planner~\cite{Qureshi2020MPNet}.
Neural Informed RRT* utilizes point clouds to guide sampling within an admissible ellipsoid~\cite{NeuralInformedRRT}.
Genetic Informed Trees (GIT*) employs reinforced genetic programming to evolve heuristic functions that incorporate obstacle repulsion and the relative importance of vertices~\cite{zhang2025git}.

The computational cost of edge evaluation also depends on the connectivity of the underlying graph.
Fully Connected Informed Trees (FCIT*) eliminates nearest-neighbor queries by searching a fully connected graph~\cite{wilson2025fcit}.
Adaptively Prolated Trees (APT*) adjusts the batch size according to the informed-set volume and adapts the shape of an ellipsoidal neighborhood based on the distribution of nearby samples~\cite{zhang2025apt}.

Planning problems with identical configuration dimensions and informed-set volumes may exhibit substantially different invalid-sample ratios.
Moreover, the global invalid ratio does not capture the spatial distribution of invalid samples. For instance, a narrow passage may contain only a few vertices of the current best path, although the local invalid ratio at a vertex within the passage is high.
This difference motivates the use of local invalid ratios along the path to determine the batch size and around each expanded vertex to adjust the neighbor count.

\subsection{Proposed Algorithm and Contributions}
In this article, we propose Fuzzy Learning Informed Trees (FLIT*), a sampling-based motion planner that adaptively determines the batch size and neighbor count during search. FLIT* employs a duo-branch Takagi--Sugeno--Kang (TSK) fuzzy system~\cite{takagi1985} to guide these two decisions based on global and local observations of the planning environment (Fig.~\ref{fig:framework}). Each observation can activate several fuzzy rules to different degrees. The resulting rule weights determine how the individual recommendations contribute to the~final~output of each branch.

Both branches observe the global invalid ratio and a proxy for the volume of the informed set.
B-Net determines the number of new valid samples based on local observations near the start or along the current best path.
K-Net adjusts the baseline neighbor count based on local observations around the vertex being expanded.
We train both branches with deep deterministic policy gradient (DDPG).
They share rewards for finding and improving paths, but each branch discounts these rewards from its own decision time.

We evaluated the proposed planner on 12 simulated non-convex motion planning tasks in dimensions ranging from $\mathbb{R}^4$ to $\mathbb{R}^{16}$. Among the tested state-of-the-art (SOTA) planners, FLIT* achieved the lowest median time to the initial path and the lowest median final path cost on all 12 tasks. Over 50 trials per planner per task, FLIT* achieved the highest success rate in both dual-arm tomato transfer and shelf exchange with the Unitree G1 humanoid robot (Fig.~\ref{fig:real-world}).

The contributions of this work are summarized as follows:
\begin{enumerate}
 \setlength{\itemsep}{0pt}\setlength{\parskip}{0pt}
 \item \textit{Duo-branch fuzzy framework.} Each actor fuzzifies its observations and combines 27 Takagi--Sugeno--Kang rule outputs to set the batch size or neighbor multiplier.
 \item \textit{DDPG actor--critic training.} Separate critics train the two fuzzy actors with shared path-cost rewards discounted from each actor's decision time.
 \item \textit{Real-world robotic manipulation.} FLIT* achieved the highest success rate among the evaluated planners on both robot tasks, with 50 trials per planner on each task.
\end{enumerate}

The rest of this article is organized as follows. Section~\ref{sec:task} defines the planning problem and the two fuzzy actors. Section~\ref{sec:learn} describes their training. Section~\ref{sec:theory} analyzes rule sensitivity and conditional convergence. Section~\ref{sec:eval} reports the simulation and robot experiments, and Section~\ref{sec:conclusion} concludes the article.

\section{Fuzzy Learning Informed Trees (FLIT*)}\label{sec:task}
\begin{figure*}[t]
\centering
\setlength{\abovecaptionskip}{4pt}
\includegraphics[page=1,trim=0bp 42bp 0bp 0bp,clip,width=\linewidth]{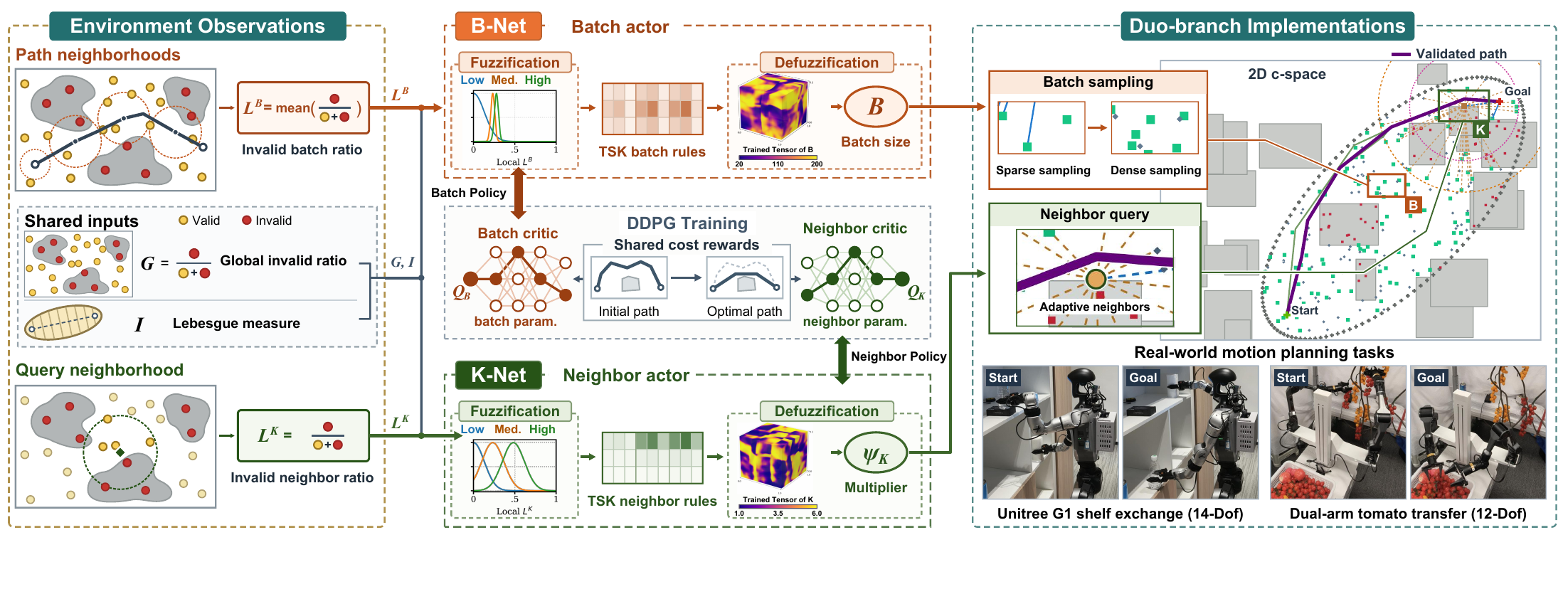}
\caption{Overview of FLIT*. The batch actor B-Net and the neighbor actor K-Net share the global invalid ratio \(G\) and a proxy \(I\) for the Lebesgue measure of the informed set. The local inputs \(L^B\) and \(L^K\) describe the path and query neighborhoods, respectively. Colors in the two tensors indicate the consequents of the TSK batch and neighbor rules. The normalized firing strengths determine how much each consequent contributes to the output. The upper-right insets illustrate how the batch size \(B\) and multiplier \(\psi_K\) affect sampling and neighbor queries. During DDPG training, the batch critic \(Q_B\) and neighbor critic \(Q_K\) use shared cost rewards from the search. The lower-right panel shows the two real-world motion planning tasks.}
\label{fig:framework}
\end{figure*}

We first formulate the planning problem and describe the environment observations in Fig.~\ref{fig:framework}. We then explain how the two branches apply fuzzy rules to determine the batch size and the number of neighbors requested at each expansion.

\subsection{Problem Formulation}
\textit{Optimal Planning:} For motion planning task $\tau$, let $X_\tau\subset\mathbb{R}^{d_\tau}$ be a bounded configuration space and $\obs\subset X_\tau$ the set of configurations in collision with static obstacles.
The start $x_s$ and goal $x_g$ are distinct points in the free space $\free\coloneqq X_\tau\setminus\obs$.
Let $\Sigma_\tau$ denote all absolutely continuous paths $\sigma:[0,1]\to X_\tau$ from $x_s$ to $x_g$ that stay in $\free$~\cite{karaman2011sampling}.
The cost $c:\Sigma_\tau\to\mathbb{R}_{\geq 0}$ assigns each path its Euclidean length $c(\sigma)\coloneqq\int_0^1\|\dot{\sigma}(u)\|_2\,du$.
When the minimum is attained, an optimal path $\sigma^*$ satisfies
\begin{equation}
\begin{aligned}
\sigma^* \in \arg\min_{\sigma\in\Sigma_\tau}
\bigl\{c(\sigma)\mid{}&
\sigma(0)=x_s,\ \sigma(1)=x_g,\\
&\sigma(u)\in\free\quad\forall u\in[0,1]\bigr\}.
\end{aligned}
\label{eq:planning_cost}
\end{equation}

The set $\mathbb{R}_{\geq 0}$ consists of all nonnegative real numbers.
The optimal cost is $c^*\coloneqq\inf_{\sigma\in\Sigma_\tau}c(\sigma)$.

FLIT* represents a path by a sequence of configurations and checks for collisions along each interpolated edge.
For a piecewise linear path, the cost in Eq.~\eqref{eq:planning_cost} is the sum of the Euclidean distances between successive configurations.
The first feasible path it validates is the initial path.
We denote the best path found so far by $P$ and its cost by $c(P)$.
At the time limit $T_\tau>0$, FLIT* returns $P$ or reports failure if it has found no feasible path.

\subsection{Environment Observations}
Both branches utilize the same sample records. Let $S^+$ and $S^-$ contain the valid and invalid sampled states retained by the improvement filter at the current best path cost. These records exclude collision checks along candidate edges. For finite collections $V$ and $U$ and a fallback value $b$, we define the invalid-sample ratio as follows:
\begin{equation}
 \phi(V,U;b)\coloneqq 
 \begin{cases}|U|/(|V|+|U|),& |V|+|U|>0,\\ b,&\text{otherwise}.\end{cases}\label{eq:invalid_fraction}
\end{equation}

The global invalid ratio $G\coloneqq \phi(S^+,S^-;0)$ is the fraction of all retained samples that are invalid. The second shared input, $I$, is a clipped proxy for the Lebesgue measure of the informed set.

Before finding its initial path, FLIT* samples from $X_\tau$ and sets $I=1$. Once a path of cost $c$ is available, the planner samples within the corresponding informed region and uses
\[
 I\coloneqq \clip_{[0,1]}\bigl(\min\{V_d(c),V_X\}\bigr).
\]

Here $V_X$ is the domain volume and $V_d(c)$ is the volume of the prolate hyperspheroid defined by the endpoints and the current best cost~\cite{gammell2018informed}. The smaller volume bounds the volume of their intersection, which may include obstacles. We express both volumes in task coordinates.

The two shared inputs describe different aspects of the search. A shorter path can restrict the sampling region even when the fraction of rejected samples changes little. Conversely, two regions of similar volume can have very different invalid ratios. To determine where invalid samples occur within a region, we also examine the records near a given state.

Let $S_r^\pm(x)$ contain the records within Euclidean distance $r$ of $x$. The local ratio is $l(x)\coloneqq \phi(S_r^+(x),S_r^-(x);G)$. Write $q\coloneqq \max(2,|S^+|+|S^-|)$ and $d\coloneqq d_\tau$, and let $\zeta_d$ denote the volume of the unit $d$-ball. For $G<1$, the observation radius is
\begin{equation}
 r\coloneqq \eta\left[2(1+1/d)\frac{V_X}{(1-G)\zeta_d}
               \frac{\log q}{q}\right]^{1/d}.
 \label{eq:radius}
\end{equation}

We set $\eta=1.001$. Under a uniform valid-sample density of $q(1-G)/V_X$, this radius gives a target of $2\eta^d(1+1/d)\log q$ valid records away from boundaries. Using $V_X$ gives a larger radius than using the volume of a smaller informed region. Both branches use this radius and fall back on $G$ for an empty neighborhood or when $G=1$.

A batch adds samples to the graph, whereas a neighbor query concerns a single vertex. Before the initial path is found, B-Net uses the invalid batch ratio $L^B\coloneqq l(x_s)$ near the start. Once a path is available, B-Net averages $l(x)$ over the $n_P$ states of the current best path. Each state contributes equally, regardless of its spacing from adjacent states. This average describes the neighborhoods along the route that the planner is trying to improve.

A vertex expansion may occur near a narrow passage or far from the current best path. K-Net therefore considers the invalid neighbor ratio $L^K\coloneqq l(x_q)$ at the query point. Two vertices in the same graph can thus share $G$ and $I$ yet lead to different neighbor requests.
Alg.~\ref{alg:obs} combines these inputs into the observation $o^h\coloneqq (G,L^h,I)$ for branch $h\in\{B,K\}$.

\subsection{Fuzzy Inference in B-Net and K-Net}\label{sec:policy}
Each branch utilizes normalized firing strengths to weight the consequents of its TSK rules~\cite{jang1993anfis}. During fuzzification, the three inputs $x_1\coloneqq G$, $x_2\coloneqq L^h$, and $x_3\coloneqq I$ are each assigned degrees of membership in the labels Low, Medium, and High. The Gaussian membership functions have the following form, with centers in increasing order:

\begin{equation}
 \mu^h_{jk}(x_j)\coloneqq \exp\!\left[-\frac{(x_j-m^h_{jk})^2}{2(\sigma^h_{jk})^2}\right],
 \quad k\in\{1,2,3\}.\label{eq:gaussian}
\end{equation}

We initialize the centers in Eq.~\eqref{eq:gaussian} using quantiles of observations from short planning runs with fixed actions. When the local ratio is often zero, we use positive observations for the Medium and High centers so that the Low label covers neighborhoods with no recorded invalid samples. The calibration quantiles define disjoint, ordered intervals $[\ell^h_{jk},u^h_{jk}]$ for the centers. We constrain the centers to these intervals and the widths to $[\sigma_{\min},\sigma_{\max}]\subset(0,\infty)$ as follows:
\begin{align}
 m^h_{jk} &\coloneqq \ell^h_{jk} + (u^h_{jk} - \ell^h_{jk})\sigm(\alpha^h_{jk}),\nonumber\\
 \sigma^h_{jk} &\coloneqq \sigma_{\min} + (\sigma_{\max} - \sigma_{\min})\sigm(\beta^h_{jk}).\label{eq:membership_bounds}
\end{align}

In Eq.~\eqref{eq:membership_bounds}, the logistic sigmoid $\sigm(\cdot)$ maps the unconstrained parameters $\alpha^h_{jk},\beta^h_{jk}\in\R$ to bounded centers and widths. The disjoint intervals preserve the relative ordering of the centers throughout the training process.

Each of the 27 combinations of input labels defines a TSK rule. For example, the labels High, Low, and High describe a relatively high global invalid ratio, a low local invalid ratio, and a large informed set. In B-Net, the local label refers to the start or path neighborhoods, and the consequent recommends a number of valid samples. In K-Net, it refers to the query neighborhood, and the consequent recommends a dimensionless neighbor multiplier.

A rule fires most strongly when all three inputs match its labels closely. For $r\coloneqq (k_1,k_2,k_3)\in\mathcal K\coloneqq \{1,2,3\}^3$, the product of the three memberships gives its firing strength $f_r^h$. Defuzzification weights each consequent $z_r^h$ by its share $w_r^h$ of the total firing strength:
\begin{align}
 f_r^h(o)&\coloneqq \prod_{j=1}^3\mu^h_{j k_j}(x_j),\qquad
 w_r^h(o)\coloneqq \frac{f_r^h(o)}{\sum_{v\in\mathcal K} f_v^h(o)},\nonumber\\
 \pi_h(o)&\coloneqq \sum_{r\in\mathcal K}w_r^h(o)\,z_r^h . \label{eq:rule}
\end{align}

The color scales in Fig.~\ref{fig:framework} show these consequents for each combination of global ratio, local ratio, and informed-set measure. B-Net rounds its output to the target batch size $B\coloneqq \lfloor\pi_B(o^B)+1/2\rfloor$. K-Net uses its continuous output $\psi_K\coloneqq \pi_K(o^K)$ to scale the baseline neighbor count.

We parameterize each consequent as $z_r^h\coloneqq a_h^-+(a_h^+-a_h^-)\sigm(\gamma_r^h)$ with $\gamma_r^h\in\R$. The bounds $[a_h^-,a_h^+]$ are $[20,200]$ for B-Net and $[1,6]$ for K-Net. The normalized weights are nonnegative and sum to one, so these bounds also apply to the continuous output of each branch.

Each branch receives three scalar observations regardless of the configuration space dimension. Each rule therefore combines only three Gaussian memberships, even in high-dimensional tasks~\cite{softmaxNeuralNetwork}. With nine centers, nine widths, and 27 consequents per branch, the controller has 90 parameters $\Theta=(\theta_B,\theta_K)$ across all dimensions considered here.

The membership functions and consequents remain fixed during planning. The normalized firing strengths in Eq.~\eqref{eq:rule} vary with the observations, allowing FLIT* to adjust the batch size and neighbor multiplier as the search progresses.

\subsection{Batch Sampling and Neighbor Queries}
FLIT* starts with an initial batch of $B_0$ valid samples. For each subsequent batch, B-Net sets the target number of new valid samples. Sampling continues until the target is met or the time limit is reached. Valid samples enter the graph, and both valid and invalid samples can contribute to later observations. FLIT* prioritizes candidate edges and checks the corresponding motions for collisions~\cite{Zhang2024adaptive}.

When the search needs a new neighbor list at $x_q$, K-Net supplies the multiplier $\psi_K$. FLIT* scales the baseline count to determine how many neighbors to request before filtering:
\begin{equation}
 K_{\rm req}\coloneqq \min\!\left\{\left\lceil a_d\psi_K\log(\max\{2,n\})\right\rceil,\, n_{\rm avail}\right\}.
 \label{eq:kreq}
\end{equation}

The baseline coefficient is $a_d\coloneqq \eta e(1+1/d)$. The count $n$ includes the retained valid random samples, and $n_{\rm avail}$ denotes the number of available vertices. A larger neighbor count allows the planner to consider connections to more distant vertices. Excluding the query point and filtering inadmissible edges can leave fewer candidates for expansion.

\begin{algorithm}[t]
\caption{Fuzzy Learning Informed Trees}\label{alg:plan}
\Input{$\tau$, $T_\tau$, $B_0$, $\pi_\Theta=(\pi_B,\pi_K)$}
\Output{Current best path $P$, or $\emptyset$}
$P\gets\emptyset$, $c_{\rm best}\gets\infty$\;
Initialize the search with $B_0$ valid samples\;
\While{$t<T_\tau$}{
 $e\gets\mathrm{NextSearchEvent}(T_\tau)$\;
 \uIf{$e=\mathrm{Batch}$}{
  $o^B\gets\mathrm{Observe}(B)$\nllabel{ln:batch-observe}\;
  \textcolor{purple}{$B\gets\lfloor\pi_B(o^B)+1/2\rfloor$}\;
  Draw states until $B$ pass or time expires\nllabel{ln:batch-sample}\;
 }
 \uElseIf{$e=\mathrm{Neighbor}(x_q)$}{
  $o^K\gets\mathrm{Observe}(K,x_q)$\nllabel{ln:neighbor-observe}\;
  \textcolor{purple}{$\psi_K\gets\pi_K(o^K)$}\;
  Request $K_{\rm req}$ neighbors by Eq.~\eqref{eq:kreq}\nllabel{ln:neighbor-query}\;
 }
 \uElseIf{$e=\mathrm{ValidatedPath}(P')$ \textnormal{and} $c(P')<c_{\rm best}$}{
  $P\gets P'$, $c_{\rm best}\gets c(P')$\;
 }
 \ElseIf{$e=\mathrm{Stop}$}{\Return $P$\;}
}
\Return $P$\;
\end{algorithm}

\begin{algorithm}[t]
\caption{Observations for B-Net and K-Net}\label{alg:obs}
\Input{Task $\tau$ (domain, start, goal), branch $h$, records $S^\pm$, path $P$, query point $x_q$ if $h=K$}
\Output{Observation $o^h$}
$G\gets \phi(S^+,S^-;0)$\Comment*[r]{global invalid-sample ratio}
\uIf{$G=1$}{$l(x)\gets G$\;}
\Else{$r\gets$ radius from Eq.~\eqref{eq:radius}\;
$l(x)\gets \phi(S_r^+(x),S_r^-(x);G)$\;}
\uIf{$h=K$}{\textcolor{purple}{$L\gets l(x_q)$}\nllabel{ln:local-query}\Comment*[r]{query point}}
\uElseIf{$P=\emptyset$}{\textcolor{purple}{$L\gets l(x_s)$}\Comment*[r]{before initial path}}
\Else{\textcolor{purple}{$L\gets n_P^{-1}\sum_{x\in P}l(x)$}\nllabel{ln:local-path}\Comment*[r]{current best path}}
$I\gets 1$ if $P=\emptyset$, else $\clip_{[0,1]}(\min\{V_d(c(P)),V_X\})$\;
\Return $(G,L,I)$\;
\end{algorithm}
FLIT* caches the resulting lists. When it validates the initial path or finds a shorter one, the cost of the new path determines the informed region, and its states define the neighborhoods for the next batch decision (Alg.~\ref{alg:plan}).

\section{Reinforcement Learning for B-Net and K-Net}\label{sec:learn}
Both branches share rewards for finding the initial path and reducing its cost (Fig.~\ref{fig:framework}). Each branch discounts these rewards from its own decision time~\cite{sutton1999temporal}.

We trained the FLIT* controller to adapt the batch size and neighbor count during motion planning. Each episode began with a new seed, a fresh graph, and one valid sample ($B_0=1$). The rule parameters and replay buffers persisted across episodes. At evaluation, we used $B_0\in[20,200]$, giving the first adaptive batch decision a larger initial sample record.

Training comprised 128 episodes in each dimension $d_\tau\in\{2,4,8,16\}$, totaling $2{,}278.4\,\mathrm{s}$ of active planning time across 512 episodes. The learned parameters of B-Net and K-Net remained fixed during evaluation.

\begin{figure}[!b]
\centering
\includegraphics[width=\columnwidth,trim=0 19.5bp 0 0,clip]{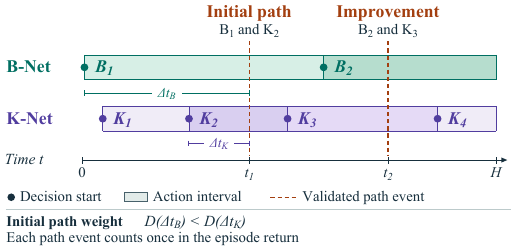}
\caption{Illustrative timeline of batch ($B_i$) and neighbor ($K_i$) decisions. The initial path at $t_1$ credits $B_1$ and $K_2$. The delay from $B_1$ is longer, so its discount weight is smaller. The shorter path at $t_2$ credits $B_2$ and $K_3$.}\label{fig:creditclock}
\end{figure}

\subsection{Reward Design}
We reward early solutions and subsequent path improvements.
At active planning time $t$, the best cost $c(t)$ is infinite before the first solution and decreases with each shorter validated path. For each task, we precompute a collision-checked reference path of cost $c_{\rm ref}$ with positive clearance. For $\kappa>0$, we define the path utility as follows:
\begin{equation}
 U(t)\coloneqq \begin{cases}\exp[-\kappa\max(0,c(t)/c_{\rm ref}-1)],&c(t)<\infty,\\
 0,&c(t)=\infty.\end{cases}\label{eq:path_utility}
\end{equation}

At path update $\nu$, let $U_\nu\coloneqq U(t_\nu)$, with $U_0=0$. The count $m_\nu$ records how many of the two cost thresholds, $\xi_1c_{\rm ref}$ and $\xi_2c_{\rm ref}$, the path reaches for the first time at that update. Both branches receive the following event reward:
\begin{equation}
 r_\nu\coloneqq \lambda_1(U_\nu-U_{\nu-1})+\mathbf{1}_{\nu=1}(\lambda_2+\lambda_3U_\nu)+\lambda_4m_\nu .\label{eq:event_reward}
\end{equation}

Here $\lambda_1$ weights the utility gain, $\lambda_2$ and $\lambda_3$ set the fixed and quality-dependent bonuses for the initial path, and $\lambda_4$ rewards each new threshold reached. The running reward rate $\rho(t)\coloneqq U(t)/(1\,{\rm s})-0.1/H$ also rewards high-quality paths for as long as they remain available. At the training horizon $H$, the terminal reward $r_T$ is $0.05U(H)$ if a feasible path was found and $-2$ otherwise.

We discount rewards by elapsed active planning time using $D(t)\coloneqq 2^{-t/\tau_{1/2}}$. The horizon and half-life $(H,\tau_{1/2})$ were $(0.8,0.08)\,\mathrm{s}$ in 2D, $(2,0.2)\,\mathrm{s}$ in 4D, $(5,0.5)\,\mathrm{s}$ in 8D, and $(10,1.5)\,\mathrm{s}$ in 16D. A longer half-life reduces discounting for rewards received later in a decision interval. We fixed the reward hyperparameters at $\kappa=12$, $(\xi_1,\xi_2)=(1.05,1.02)$, and $(\lambda_1,\lambda_2,\lambda_3,\lambda_4)=(0.2,0.2,5,0.2)$.

\subsection{Reward Discounting and Actor--Critic Training}
Several neighbor queries may occur between two batch decisions (Fig.~\ref{fig:creditclock}). Both branches receive the same reward for a path improvement, but each discounts it from its own decision time $s$. Let $u$ denote the next decision time for that branch or the episode end. We discount rewards over this interval:
\begin{align}
 R(s,u)\coloneqq {}&\sum_{\nu:\,t_\nu\in[s,u)}D(t_\nu-s)r_\nu \nonumber\\
 &+\int_s^u D(t-s)\rho(t)\,dt+\delta_T D(H-s)r_T .\label{eq:interval}
\end{align}

The indicator $\delta_T$ equals one for the interval ending at $H$ and zero otherwise. In Fig.~\ref{fig:creditclock}, the initial path at $t_1$ falls in the intervals of $B_1$ and $K_2$. Since $B_1$ precedes $K_2$, the same event receives a smaller discount weight for $B_1$. The higher utility also contributes to the running reward for as long as that path remains the best one.

Over an entire episode $\omega$, the shared rewards give the return $\mathcal R(\omega)\coloneqq R(0,H)$. Our objective is the expected return:
\begin{equation}
 J(\Theta)\coloneqq \mathbb E_{\omega\mid\Theta}[\mathcal R(\omega)].
 \label{eq:objective}
\end{equation}

Each critic estimates the return for its own branch from rewards discounted over that branch's decision intervals.

Reinforcement signals have been used to tune fuzzy controllers~\cite{berenji1992learning,FuzzyMachineLearning}. We trained the actors in Alg.~\ref{alg:train} using DDPG, which applies the deterministic policy gradient to continuous actions~\cite{silver2014dpg,lillicrap2015}. We first sampled actions uniformly, then added Gaussian noise of decreasing amplitude to the active actor's output. Each branch stored its executed actions and interval rewards in a separate buffer of $10^5$ transitions. We stratified replay by whether the planner had found an initial path and whether the local invalid ratio $L^h$ \mbox{at the decision was zero or positive}.

The batch and neighbor critics, $Q_B$ and $Q_K$, each estimate $Q_h(o,a,\chi)$ for an action $a$ at observation $o$. The training context $\chi$ contains the remaining-time fraction and log-scaled graph size. Each critic had three fully connected hidden layers of 128 units with LeakyReLU activations. We used actor and critic learning rates of $10^{-4}$ and $10^{-3}$, respectively, and drew minibatches of 64 transitions from each branch's buffer.

The batch target covered one decision interval. The neighbor target covered up to eight intervals, ending sooner if the episode ended. This allowed path improvements to inform earlier neighbor queries. Each target summed discounted interval rewards and, at a nonterminal endpoint $u'$, added the target critic's estimate weighted by $D(u'-s)$. An auxiliary loss fitted the Monte Carlo return to the end of the episode. Active planning time excluded exploration, replay, and gradient updates. Each actor minimized this loss with its critic fixed:
\begin{equation}
 \mathcal L_{\pi_h}\coloneqq -\mathbb E_i[Q_h(o_i,\pi_h(o_i),\chi_i)].\label{eq:actor}
\end{equation}

The gradient in Eq.~\eqref{eq:actor} passes through the weighted output in Eq.~\eqref{eq:rule}. Updating a consequent changes the recommendation of one rule. Updating a Gaussian center or width changes the membership of one label and hence the firing strengths of all rules that share it. The batch critic learns from the integer batch sizes executed during the search and supplies a gradient evaluated at B-Net's continuous output $\pi_B(o_i)$.

We evaluated each checkpoint without exploration using the same eight held-out seeds per dimension (32 episodes). We ranked checkpoints by the number of solved episodes, breaking ties by lower mean final cost ratio $c(H)/c_{\rm ref}$ on solved episodes and then by higher mean return. We omitted the cost ratio when no episode was solved and retained the earlier checkpoint in an exact tie.

\begin{algorithm}[t]
\caption{Training the FLIT* controller}\label{alg:train}
\Input{Motion planning tasks ($d_\tau\in\{2,4,8,16\}$), training seeds, training horizons $H$, calibration data}
\Output{Trained FLIT* controller $\pi_{\Theta^\star}$}
$\Theta\gets\mathrm{InitializeRules}(\text{calibration data})$\;
\ForEach{scheduled task and training seed}{
 Set $H$ and $\tau_{1/2}$ for the task dimension\;
 Initialize FLIT* with $B_0=1$ and $c_{\rm best}\gets\infty$\;
 \While{$t<H$}{
  \If{a decision of type $h\in\{B,K\}$ is due}{
   Read $o^h$ by Alg.~\ref{alg:obs}, using $x_q$ if $h=K$\;
   $a\gets\mathrm{Explore}(\pi_h(o^h))$; round $a$ if $h=B$\;
   Execute $a$ and log $(t,o^h,a)$ for $h$\;
  }
  Advance the search and read the current best cost $c$\;
  \If{$c<c_{\rm best}$}{
   \textcolor{purple}{Record event reward $(t_\nu,r_\nu)$ at $t_\nu=t$}\;
   $c_{\rm best}\gets c$\;
  }
 }
 \ForEach{$h\in\{B,K\}$}{
  \ForEach{action interval $[s,u)$ of $h$}{
   Store interval with $R(s,u)$ from Eq.~\eqref{eq:interval}\nllabel{ln:replay-store}\;
  }
  Fit $Q_h$ from replay; update $\theta_h$ by Eq.~\eqref{eq:actor}\nllabel{ln:replay-update}\;
 }
}
$\Theta^\star\gets$ checkpoint selected on development runs\;
\Return $\pi_{\Theta^\star}$\;
\end{algorithm}

\subsection{Learned Membership Functions and Rule Consequents}
\begin{figure}[!htb]
\centering
\includegraphics[width=\columnwidth]{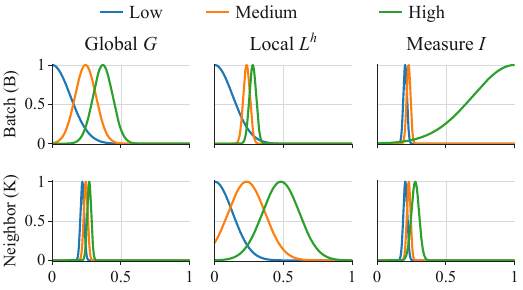}
\caption{Gaussian memberships before rule-weight normalization. The rows show B-Net (top) and K-Net (bottom). Columns show the global and local invalid-sample ratios $G$ and $L^h$ and the informed-set measure $I$.}\label{fig:mfs}
\end{figure}

Fig.~\ref{fig:mfs} shows the Gaussian membership functions learned by B-Net and K-Net. Three labels per input yield 27 rules for each branch (Tab.~\ref{tab:rules}). Each row of Tab.~\ref{tab:rules} pairs a batch size with a neighbor multiplier for the same combination of labels. Although the two branches share the same rule structure, each learns its own \mbox{membership functions and consequents}.

\begin{table}[!htb]
\caption{Learned batch and neighbor consequents for the 27 TSK rules.}\label{tab:rules}
\centering\normalsize
\setlength{\tabcolsep}{2.8pt}
\renewcommand{\arraystretch}{1.04}
\setlength{\arrayrulewidth}{0.32pt}
\setlength{\dashlinedash}{1.8pt}\setlength{\dashlinegap}{1.6pt}
\resizebox{\columnwidth}{!}{\begin{tabular}{@{}rcccrr<{\hspace{2pt}}:>{\hspace{2pt}}rcccrr@{}}
\toprule
$r$ & $G$ & $L^h$ & $I$ & $z_r^B$ & $z_r^K$ & $r$ & $G$ & $L^h$ & $I$ & $z_r^B$ & $z_r^K$ \\
\midrule
1  & L & L & L & 186.31 & 1.07 & 15 & M & M & H & 167.80 & 1.01 \\
2  & L & L & M & 194.56 & 3.81 & 16 & M & H & L & 179.61 & 1.01 \\
3  & L & L & H & 150.72 & 2.25 & 17 & M & H & M & 28.30  & 3.41 \\
4  & L & M & L & 108.79 & 2.09 & 18 & M & H & H & 46.93  & 1.01 \\
5  & L & M & M & 81.04  & 3.51 & 19 & H & L & L & 40.05  & 1.03 \\
6  & L & M & H & 176.18 & 1.19 & 20 & H & L & M & 168.01 & 1.75 \\
7  & L & H & L & 191.09 & 1.01 & 21 & H & L & H & 194.52 & 1.02 \\
8  & L & H & M & 96.15  & 3.20 & 22 & H & M & L & 50.19  & 1.05 \\
9  & L & H & H & 160.52 & 1.90 & 23 & H & M & M & 94.04  & 1.06 \\
10 & M & L & L & 30.30  & 1.01 & 24 & H & M & H & 42.37  & 1.34 \\
11 & M & L & M & 99.42  & 1.08 & 25 & H & H & L & 26.58  & 1.02 \\
12 & M & L & H & 76.55  & 1.01 & 26 & H & H & M & 190.75 & 1.17 \\
13 & M & M & L & 193.68 & 1.14 & 27 & H & H & H & 134.77 & 1.29 \\
14 & M & M & M & 103.91 & 2.72 & \multicolumn{6}{c}{} \\
\bottomrule
\end{tabular}}
\par\smallskip\footnotesize L = Low,\quad M = Medium,\quad H = High.
\end{table}

For the local input $L^B$, the Medium and High membership functions have narrow, closely spaced peaks, whereas the Low function covers a broader range. At $L^B=0.40$, the Low membership exceeds the Medium and High memberships. After normalization, the rules with a Low local label contribute most of the total rule weight. The memberships of $G$ and $I$ determine how this weight is distributed among the nine rules.

Rules 21, 24, and 27 in Tab.~\ref{tab:rules} illustrate how B-Net responds to local observations. All three have High labels for $G$ and $I$. Rule 24 recommends a smaller batch than rules 21 and 27. Shifting weight from rule 21 to rule 24 favors a smaller batch, whereas shifting weight from rule 24 to rule 27 has the opposite effect. A higher local invalid-sample ratio does not necessarily lead to a larger batch.

In K-Net, the Medium and High membership functions for $L^K$ overlap over a wider range than those for $L^B$. Thus, both labels can contribute to a neighbor query even when only one would have appreciable weight in a batch decision at the same local ratio. For Low $G$ and Medium $I$, the rules generally favor larger neighbor multipliers. In contrast, rules with High $G$ tend to recommend smaller multipliers (Tab.~\ref{tab:rules}). In each branch, the response to a change in the local ratio depends on how the weights shift among rules with different consequents.

\section{Rule Sensitivity and Conditional Convergence}\label{sec:theory}
We first examine how the learned rules determine each actor's response to a change in its observations. We then establish the conditions on sampling, graph approximation, and path recovery under which the best path cost converges to the optimum.

\subsection{Contributions of Individual Fuzzy Rules}\label{sec:analysis}
We examine how changes in rule weights affect each actor's output.
We omit the branch superscript. At observation $o$, rule $r$ contributes $w_r(o)z_r$ to the continuous output. We introduce a common reference value $b$ to quantify each rule's contribution to the output change.

\begin{proposition}\label{prop:attrib}
For finite inputs and fixed positive Gaussian widths, the continuous output lies between the smallest and largest consequent. For observations $o,o'$ and any scalar~$b$,
\begin{equation}
 \pi(o')-\pi(o)=\sum_{r\in\mathcal K}
               [w_r(o')-w_r(o)](z_r-b). \label{eq:decomp}
\end{equation}

If $D_z\coloneqq \max_r z_r-\min_r z_r$, then
\begin{equation}
 |\pi(o')-\pi(o)|\leq \tfrac12 D_z
                 \sum_{r\in\mathcal K}|w_r(o')-w_r(o)|.\label{eq:bound}
\end{equation}
\end{proposition}
\begin{proof}
The normalized weights are positive and sum to one, so Eq.~\eqref{eq:rule} is a convex combination of the consequents. Subtracting the two outputs gives Eq.~\eqref{eq:decomp} because the weight differences sum to zero. Applying the triangle inequality to Eq.~\eqref{eq:decomp} with $b=(\max_r z_r+\min_r z_r)/2$ gives the stated bound on the change in the continuous output.
\end{proof}
Taking $b=\pi(o)$ in Eq.~\eqref{eq:decomp} gives a direct interpretation. A rule that gains weight contributes positively to the change if its consequent exceeds the previous output and negatively if it falls below it. A rule with a consequent close to $\pi(o)$ contributes little even if its weight changes appreciably. The sum of these contributions determines the direction of the response.

\subsubsection{Sensitivity to the Local Invalid-Sample Ratio}
Write $L\coloneqq L^h$ and let $p_{jk}(x_j)\coloneqq \mu_{jk}(x_j)\big/\sum_v\mu_{jv}(x_j)$ be the normalized membership of label $k$ for input $x_j$. Since every combination of labels has a rule, its normalized firing strength factors as
\begin{equation}
 w_{(i,j,k)}(G,L,I)=p_{1i}(G)\,p_{2j}(L)\,p_{3k}(I).\label{eq:factor_weights}
\end{equation}

Summing Eq.~\eqref{eq:factor_weights} over $i$ and $k$ gives the total weight $p_{2j}(L)$ of the nine rules sharing local label $j$. This is the label weight discussed in Section~\ref{sec:learn} for $L^B=0.40$. For fixed $G$ and $I$, the corresponding recommendation averages the nine consequents according to their global and informed-set memberships:
\begin{equation}
 v_j(G,I)\coloneqq \sum_{i,k}p_{1i}(G)p_{3k}(I)\,z_{(i,j,k)}.\label{eq:local_recommendation}
\end{equation}

We can now express the continuous output as $\pi(G,L,I)=\sum_j p_{2j}(L)v_j(G,I)$. Only the local membership weights vary with $L$. Write $x\coloneqq L$ and $p_k(x)\coloneqq p_{2k}(x)$. The logarithm of the Gaussian membership for local label $k$ has derivative

\begin{equation}
 s_k(x)\coloneqq -(x-m_{2k})/\sigma_{2k}^{\,2}.\label{eq:log_membership_slope}
\end{equation}

Using Eq.~\eqref{eq:log_membership_slope}, we obtain
\begin{align}
 p'_k&=p_k(s_k-\textstyle\sum_\ell p_\ell s_\ell),\nonumber\\
 \frac{\partial\pi}{\partial L}
 &=\sum_k p_k(v_k-\pi)s_k
   =\operatorname{Cov}_{p}(v_k,s_k)\nonumber\\
 &=\sum_{k<\ell}p_kp_\ell(v_\ell-v_k)(s_\ell-s_k).
 \label{eq:localslope}
\end{align}

The last equality expands the covariance over pairs of labels. A pair contributes positively if the label with the larger recommendation also has the larger log-membership slope. The factor $p_kp_\ell$ gives more influence to pairs whose labels both have appreciable weight. This connects the local response to the overlap of the curves in Fig.~\ref{fig:mfs}.

For example, the narrow Medium and High functions in B-Net can exchange weight over a small interval of $L^B$. The effect on the output depends on the difference between their conditional recommendations in Eq.~\eqref{eq:local_recommendation}. Even a large shift in weight between two labels has little effect if the corresponding recommendations are close. Farther from the two peaks, the Low label dominates and the products of paired weights become small.

With equal local widths, $s_\ell-s_k=(m_{2\ell}-m_{2k})/\sigma^2$. Ordered centers and $v_1\leq v_2\leq v_3$ then give a nondecreasing response. This ordering holds for every $G$ and $I$ if $z_{(i,1,k)}\leq z_{(i,2,k)}\leq z_{(i,3,k)}$ for all $i,k$, since positive averaging preserves order. FLIT* learns widths and consequents separately. With the unequal widths in Fig.~\ref{fig:mfs}, even the order of the log-membership slopes can change as $L$ varies.

Tab.~\ref{tab:localslope-sign} gives the signs of the derivatives in Eq.~\eqref{eq:localslope} for four pairs of fixed values of $G$ and $I$. At $G=0.1$, a small increase in $L^B$ raises the continuous batch output near $0.15$ and lowers it near $0.25$ for both values of $I$. For the same values of $G$ and $I$, the neighbor multiplier decreases locally at both $L^K=0.15$ and $L^K=0.25$. During planning, the two local ratios may differ because the branches observe different neighborhoods.

\begin{table}[t]
\centering
\caption{Signs of $(\partial\pi_B/\partial L,\partial\pi_K/\partial L)$ computed from Fig.~\ref{fig:mfs} and Tab.~\ref{tab:rules}.}\label{tab:localslope-sign}
\small
\begin{tabular}{@{}cc@{\qquad}cccc@{}}
\toprule
& & \multicolumn{4}{c}{Local invalid-sample ratio $L$}\\
\cmidrule(l){3-6}
$G$ & $I$ & $0.05$ & $0.15$ & $0.25$ & $0.45$\\
\midrule
$0.1$ & $1.0$ & $(+,-)$ & $(+,-)$ & $(-,-)$ & $(-,+)$\\
$0.1$ & $0.5$ & $(+,-)$ & $(+,-)$ & $(-,-)$ & $(-,+)$\\
$0.5$ & $1.0$ & $(-,+)$ & $(-,+)$ & $(+,+)$ & $(+,-)$\\
$0.5$ & $0.5$ & $(-,+)$ & $(-,+)$ & $(+,+)$ & $(+,-)$\\
\bottomrule
\end{tabular}
\end{table}

\subsubsection{Effects on Batch Size and Neighbor Count}
The derivative in Tab.~\ref{tab:localslope-sign} gives the direction of a local change in the continuous output $\pi_B$. The target batch size $B$ changes only when that output moves into a different rounding interval. Since $|B-\pi_B|\leq1/2$, the change in $B$ differs from the continuous change in Eq.~\eqref{eq:decomp} by at most one valid sample.

For K-Net, the requested neighbor count also depends on graph size. Even with a fixed multiplier, the count may increase with $n$ according to Eq.~\eqref{eq:kreq}. Conversely, once the request includes all available vertices, increasing the multiplier leaves the candidate pool unchanged. Motion validation still determines which connections are feasible.

Each actor evaluates nine Gaussian memberships and combines 27 consequents in any configuration dimension. Computing the local observations also requires neighborhood queries. For $N$ retained records in $d$ dimensions, a direct scan costs $O(dN)$ at a query point and $O(n_PdN)$ along a path of $n_P$ states. The time to fill a batch also depends on the sample acceptance rate.

\subsection{Conditional Convergence of FLIT*}\label{sec:ao}
We examine how the adaptive batch size and neighbor count affect the search as the amount of planning work increases.
Fix a robustly feasible task $\tau$ with $c^*<\infty$ and a trained controller.
Let $\Sigma_{\tau,t}\subseteq\Sigma_\tau$ contain all feasible paths validated by FLIT* through $t$ units of planning work.
We take the minimum over an empty set to be $+\infty$.
The following condition defines almost-sure asymptotic optimality:
\begin{equation}
 \Pr\!\left(
   \limsup_{t\to\infty}
   \min_{\sigma\in\Sigma_{\tau,t}}\{c(\sigma)\}=c^*
 \right)=1 .
 \label{eq:ao}
\end{equation}

The probability is taken over the random samples and search decisions.
Since FLIT* retains its best path, the minimum is nonincreasing and the limit superior equals the limit.

B-Net selects a batch size $B_j\in[20,200]$ for each completed adaptive batch $j$.
The cumulative number of new samples $N_j\coloneqq\sum_{i=1}^{j}B_i$ therefore satisfies the following bounds:
\begin{equation}
 20j\leq N_j\leq200j,\qquad
 1\leq N_{j+1}/N_j\leq1+10/j .
 \label{eq:batchsub}
\end{equation}

For a fixed sequence of accepted samples, batching determines when the planner receives each sample.
By Eq.~\eqref{eq:batchsub}, the sample counts at batch boundaries tend to infinity.
Any reference cost sequence that converges on this sequence therefore has the same limit along the batch boundaries.
Informed sampling can change the sequence as the path improves.
For each required neighborhood $A$ of positive volume, assume that $A$ remains eligible and that, given the search history $\mathcal F_{i-1}$ before attempt $i$,
\begin{equation}
 \Pr(X_i\in A\mid\mathcal F_{i-1})\geq p_A>0 .
 \label{eq:coverage}
\end{equation}

This lower bound allows the sampling distribution to depend on past decisions.
By successive conditioning, the probability of missing $A$ in $m$ consecutive sampling attempts is at most $(1-p_A)^m$.
As $m\to\infty$, this bound vanishes after any fixed starting attempt.
Taking the countable union over possible starting attempts shows that, with infinitely many attempts, the sampler visits $A$ infinitely often almost surely.

The K-Net output is a convex combination of consequents in $[1,6]$.
Thus the multiplier in Eq.~\eqref{eq:kreq} satisfies $1\leq\psi_K\leq6$ for every observation.
Following Theorem~35 in~\cite{karaman2011sampling}, we choose $e(1+1/d)<k_0<a_d=1.001e(1+1/d)$ for comparison with Euclidean $k$-nearest PRM*.
We assume the same eligible vertices, metric, ordering of ties, insertion or rebuild convention, endpoint treatment, and availability cap for both graphs.
At the same sample count $n\geq2$, the reference graph requests $\lceil k_0\log n\rceil$ neighbors subject to this cap.
Since $a_d\psi_K\geq a_d>k_0$, FLIT* requests every neighbor in that list and at~most~$\lceil6a_d\log n\rceil$ vertices in total.

These bounds apply to the candidate list before edge validation.
An edge can still be rejected during collision checking or removed by pruning.
Convergence therefore also depends on graph approximation and path recovery~\cite{strub2022adaptively}.
Assume that, almost surely, compatible reference graphs contain feasible paths $P_j$ with $c(P_j)\to c^*$.
On the same event, assume that for every sufficiently large $j$, the search retains or validates in finite work a path of cost at most $c(P_j)+\epsilon_j$, where $\epsilon_j\geq0$ and $\epsilon_j\to0$.
For any $\delta>0$, this bound is below $c^*+\delta$ for sufficiently large $j$.
The best validated cost then remains between $c^*$ and $c^*+\delta$, establishing Eq.~\eqref{eq:ao} under these conditions.

\begin{figure}[!t]
\centering
\input{sections/benchmark_scenes}
\end{figure}
\section{Experimental Results}\label{sec:eval}
We conducted simulations and real-world manipulation experiments to evaluate the performance of FLIT*.
Tools for benchmarking motion planners include Planner Arena~\cite{moll2015benchmarking}, MotionBenchMaker~\cite{chamzas2022mbm}, and Planner Developer Tools (PDT)~\cite{gammell2022pdt}. We evaluated FLIT* with the Open Motion Planning Library (OMPL)~\cite{sucan2012open} and PDT.
On 12 simulated tasks, we compared FLIT* with \mbox{RRT-C}~\cite{kuffner2000connect}, Informed RRT*~\cite{gammell2018informed}, PRM*~\cite{karaman2011sampling}, BIT*~\cite{gammell2020batch}, AIT*~\cite{strub2020ait}, EIT*~\cite{strub2022adaptively}, and FIT*~\cite{Zhang2024adaptive}.

All planners sought to minimize path length.
For the RRT-based planners, we set the maximum edge lengths to $0.5$, $1.25$, and $3.0$ in $\mathbb{R}^4$, $\mathbb{R}^8$, and $\mathbb{R}^{16}$, respectively.
Where applicable, we used a goal bias of $5\%$, an RGG constant of $\eta=1.001$, and a rewiring factor of $1.2$.
During evaluation, we kept the parameters of the FLIT* controller fixed and selected the initial batch size $B_0$ from $[20,200]$, as described in Section~\ref{sec:learn}.
The source code for FLIT* is available at: \url{https://github.com/RobotzLd-lab/FLIT-DuoFuzzy}

\begin{figure*}[!t]
\centering
\input{sections/benchmark_figure}
\end{figure*}

\subsection{Simulation Experiments}

The four simulated geometries impose different constraints on a feasible path (Fig.~\ref{fig:benchmark-scenes}).
In Narrow Passage (NP), a wall forces the path through an offset opening.
In Random Rectangles (RR), the planner encounters axis-aligned obstacles throughout the domain.
In Dividing Walls (DW), the path must cross gaps in successive walls.
In Goal Enclosure (GE), it must enter an enclosure to reach the goal.

We tested each geometry in $\mathbb{R}^4$, $\mathbb{R}^8$, and $\mathbb{R}^{16}$.
For each task, we ran every planner 100 times using a common task seed, obstacle layout, and time limit.

\begin{table*}[!t]
\centering
\begingroup\centering
\caption{Simulation results over 100 runs per planner and task at the time limits in Fig.~\ref{fig:sim}. SR denotes success rate. Best baseline medians are bold; lower FLIT* medians are underlined. Reductions are relative to the next-best planner for each metric and task.}\label{tab:bench}
\definecolor{benchGain}{HTML}{176B3A}
\definecolor{benchLoss}{HTML}{B3261E}
\newcommand{\benchBestCell}[2]{\textbf{#2}}
\newcommand{\benchPercentCell}[2]{\ifdim#1pt<0pt\textcolor{benchLoss}{#1}\else\textcolor{benchGain}{#1}\fi}
\newcommand{\benchRowStretch}{1.25}
\newcommand{\benchGroupGap}{1pt}
\newcommand{\benchBodyRule}{\specialrule{\lightrulewidth}{0pt}{0pt}}
\begingroup
\providecommand{\benchBestCell}[2]{\cellcolor{#1!79!black}#2}
\providecommand{\benchPercentCell}[2]{\ifnum#2=1\textbf{#1}\else#1\fi}
\fontsize{8}{9.4}\selectfont
\providecommand{\benchRowStretch}{1.09}
\providecommand{\benchGroupGap}{0pt}
\providecommand{\benchBodyRule}{\midrule}
\setlength{\tabcolsep}{2.6pt}\renewcommand{\arraystretch}{\benchRowStretch}
\setlength{\dashlinedash}{0.7pt}\setlength{\dashlinegap}{1.3pt}\setlength{\arrayrulewidth}{0.35pt}
\definecolor{benchA}{HTML}{EDEDED}
\definecolor{benchB}{HTML}{E9E1EF}
\definecolor{benchC}{HTML}{FAE9DF}
\definecolor{benchD}{HTML}{EFF2DA}
\definecolor{benchE}{HTML}{F1EDF5}
\definecolor{benchF}{HTML}{E2F1F5}
\definecolor{benchG}{HTML}{E0EAF2}
\definecolor{benchH}{HTML}{FAECE6}
\newcommand{\benchRef}[1]{\textcolor{blue!75!black}{\cite{#1}}}
\resizebox{\linewidth}{!}{%
\begin{tabular}{cc*{12}{w{c}{3.02em}}}\toprule
\multirow{2}{*}{\textbf{Planner}} & \multirow{2}{*}{\textbf{Performance}} & \multicolumn{3}{c}{\textbf{Narrow Passage (NP)}} & \multicolumn{3}{c}{\textbf{Random Rectangles (RR)}} & \multicolumn{3}{c}{\textbf{Dividing Walls (DW)}} & \multicolumn{3}{c}{\textbf{Goal Enclosure (GE)}} \\
\cmidrule(lr){3-5}\cmidrule(lr){6-8}\cmidrule(lr){9-11}\cmidrule(lr){12-14}
 &  & $\mathbb{R}^{4}$ & $\mathbb{R}^{8}$ & $\mathbb{R}^{16}$ & $\mathbb{R}^{4}$ & $\mathbb{R}^{8}$ & $\mathbb{R}^{16}$ & $\mathbb{R}^{4}$ & $\mathbb{R}^{8}$ & $\mathbb{R}^{16}$ & $\mathbb{R}^{4}$ & $\mathbb{R}^{8}$ & $\mathbb{R}^{16}$ \\
\benchBodyRule
\rowcolor{benchA}\cellcolor{white} & $t_{\rm init}^{\rm med}$ (s) & 0.1531 & 0.1606 & 0.5146 & 0.1125 & 0.2940 & 1.1079 & 0.1303 & 0.2336 & 0.4357 & 0.0706 & 0.8933 & 0.0978 \\
\rowcolor{benchA}\cellcolor{white} & $c_{\rm init}^{\rm med}$ & 2.6602 & 3.4150 & 5.1229 & 1.9767 & 3.7311 & 7.4777 & 2.6221 & 3.3692 & \benchBestCell{benchA}{4.4302} & 1.7244 & 3.4234 & 3.6524 \\
\rowcolor{benchA}\cellcolor{white} & $c_{\rm final}^{\rm med}$ & 2.6602 & 3.4150 & 5.1229 & 1.9767 & 3.7311 & 7.4777 & 2.6221 & 3.3692 & 4.4302 & 1.7244 & 3.4234 & 3.6524 \\
\rowcolor{benchA}\cellcolor{white}\multirow{-4}{*}{\mbox{RRT-C}~\benchRef{kuffner2000connect}} & SR (\%) & 100 & 100 & 100 & 100 & 100 & 100 & 100 & 100 & 100 & 100 & 92 & 100 \\[\benchGroupGap]
\hdashline
\rowcolor{benchB}\cellcolor{white} & $t_{\rm init}^{\rm med}$ (s) & 0.4605 & 1.4831 & $\infty$ & 0.4117 & 1.5316 & 8.8504 & 0.4450 & 0.4407 & 1.2871 & $\infty$ & $\infty$ & $\infty$ \\
\rowcolor{benchB}\cellcolor{white} & $c_{\rm init}^{\rm med}$ & 1.6119 & 2.6152 & $\infty$ & 1.8747 & 3.3313 & 8.5902 & \benchBestCell{benchB}{2.0735} & \benchBestCell{benchB}{3.2372} & 6.0137 & $\infty$ & $\infty$ & $\infty$ \\
\rowcolor{benchB}\cellcolor{white} & $c_{\rm final}^{\rm med}$ & 1.2846 & 2.3353 & $\infty$ & 1.7168 & 3.1746 & 8.5902 & 1.8354 & 2.9164 & 5.3645 & $\infty$ & $\infty$ & $\infty$ \\
\rowcolor{benchB}\cellcolor{white}\multirow{-4}{*}{Informed RRT*~\benchRef{gammell2018informed}} & SR (\%) & 100 & 93 & 0 & 99 & 92 & 55 & 99 & 100 & 94 & 40 & 9 & 0 \\[\benchGroupGap]
\hdashline
\rowcolor{benchC}\cellcolor{white} & $t_{\rm init}^{\rm med}$ (s) & 1.5975 & 0.5997 & 1.0372 & 0.4588 & 4.4585 & $\infty$ & 1.0451 & 1.0265 & 1.1112 & 1.0523 & $\infty$ & 1.0387 \\
\rowcolor{benchC}\cellcolor{white} & $c_{\rm init}^{\rm med}$ & 2.1363 & 2.6842 & 4.2677 & 1.8260 & 5.0834 & $\infty$ & 3.0949 & 4.5097 & 7.2311 & 1.6258 & $\infty$ & 3.4590 \\
\rowcolor{benchC}\cellcolor{white} & $c_{\rm final}^{\rm med}$ & 1.6065 & 2.2186 & 3.4293 & 1.7819 & 4.6437 & $\infty$ & 2.3543 & 3.3281 & 6.0914 & 1.4727 & $\infty$ & 3.0006 \\
\rowcolor{benchC}\cellcolor{white}\multirow{-4}{*}{PRM*~\benchRef{karaman2011sampling}} & SR (\%) & 68 & 96 & 94 & 95 & 55 & 23 & 90 & 97 & 88 & 71 & 23 & 99 \\[\benchGroupGap]
\hdashline
\rowcolor{benchD}\cellcolor{white} & $t_{\rm init}^{\rm med}$ (s) & 0.1270 & 0.1173 & 0.1553 & 0.3215 & 1.2411 & $\infty$ & 0.2347 & 0.2873 & 0.3613 & 0.0852 & 1.9204 & 0.1188 \\
\rowcolor{benchD}\cellcolor{white} & $c_{\rm init}^{\rm med}$ & 1.4089 & 2.6141 & 4.1314 & 1.7612 & 3.5781 & $\infty$ & 2.0956 & 3.2708 & 5.6059 & 1.2412 & 2.0555 & 3.0659 \\
\rowcolor{benchD}\cellcolor{white} & $c_{\rm final}^{\rm med}$ & 0.5248 & 1.3484 & \benchBestCell{benchD}{2.5883} & 1.5400 & 3.0277 & $\infty$ & 1.4994 & 2.4081 & \benchBestCell{benchD}{3.6600} & 0.8557 & 1.6009 & 2.2334 \\
\rowcolor{benchD}\cellcolor{white}\multirow{-4}{*}{BIT*~\benchRef{gammell2020batch}} & SR (\%) & 100 & 100 & 100 & 100 & 93 & 32 & 100 & 100 & 100 & 100 & 61 & 100 \\[\benchGroupGap]
\hdashline
\rowcolor{benchE}\cellcolor{white} & $t_{\rm init}^{\rm med}$ (s) & 0.1097 & 0.1045 & 0.2420 & 0.1083 & 0.5384 & 9.2121 & 0.1969 & 0.2427 & 0.3849 & 0.0405 & 0.5045 & 0.1256 \\
\rowcolor{benchE}\cellcolor{white} & $c_{\rm init}^{\rm med}$ & 1.4997 & 2.6217 & 4.3672 & 1.8390 & 3.6346 & 9.9442 & 2.1779 & 3.3843 & 6.4667 & \benchBestCell{benchE}{1.2287} & \benchBestCell{benchE}{1.6656} & 3.2339 \\
\rowcolor{benchE}\cellcolor{white} & $c_{\rm final}^{\rm med}$ & 0.5274 & 1.3614 & 3.1584 & 1.4507 & 2.5548 & 7.7907 & 1.3811 & 2.3111 & 3.6665 & 0.8419 & 1.2692 & 2.3390 \\
\rowcolor{benchE}\cellcolor{white}\multirow{-4}{*}{AIT*~\benchRef{strub2020ait}} & SR (\%) & 100 & 100 & 100 & 100 & 100 & 57 & 100 & 100 & 100 & 100 & 100 & 100 \\[\benchGroupGap]
\hdashline
\rowcolor{benchF}\cellcolor{white} & $t_{\rm init}^{\rm med}$ (s) & 0.0242 & 0.0187 & 0.0397 & \benchBestCell{benchF}{0.0790} & 0.1648 & 0.6093 & 0.0438 & 0.0563 & 0.1854 & 0.0150 & 0.1031 & 0.0723 \\
\rowcolor{benchF}\cellcolor{white} & $c_{\rm init}^{\rm med}$ & 1.4534 & 2.5495 & 4.4721 & \benchBestCell{benchF}{1.7381} & 3.2551 & 7.5587 & 2.3117 & 3.7412 & 7.2031 & 1.3136 & 1.6758 & 2.8985 \\
\rowcolor{benchF}\cellcolor{white} & $c_{\rm final}^{\rm med}$ & \benchBestCell{benchF}{0.5214} & \benchBestCell{benchF}{1.2379} & 2.9026 & \benchBestCell{benchF}{1.4343} & 2.3065 & \benchBestCell{benchF}{4.5862} & \benchBestCell{benchF}{1.2483} & \benchBestCell{benchF}{2.1940} & 3.7158 & \benchBestCell{benchF}{0.8148} & \benchBestCell{benchF}{1.1398} & 2.2514 \\
\rowcolor{benchF}\cellcolor{white}\multirow{-4}{*}{EIT*~\benchRef{strub2022adaptively}} & SR (\%) & 100 & 100 & 100 & 100 & 100 & 99 & 100 & 100 & 100 & 100 & 100 & 97 \\[\benchGroupGap]
\hdashline
\rowcolor{benchG}\cellcolor{white} & $t_{\rm init}^{\rm med}$ (s) & \benchBestCell{benchG}{0.0203} & \benchBestCell{benchG}{0.0182} & \benchBestCell{benchG}{0.0326} & 0.0820 & \benchBestCell{benchG}{0.1617} & \benchBestCell{benchG}{0.5642} & \benchBestCell{benchG}{0.0434} & \benchBestCell{benchG}{0.0536} & \benchBestCell{benchG}{0.0997} & \benchBestCell{benchG}{0.0139} & \benchBestCell{benchG}{0.0550} & \benchBestCell{benchG}{0.0661} \\
\rowcolor{benchG}\cellcolor{white} & $c_{\rm init}^{\rm med}$ & \benchBestCell{benchG}{1.3654} & \benchBestCell{benchG}{2.5401} & \benchBestCell{benchG}{4.1219} & 1.7713 & \benchBestCell{benchG}{3.1534} & \benchBestCell{benchG}{7.3924} & 2.0992 & 3.5384 & 6.2243 & 1.2903 & 1.7260 & \benchBestCell{benchG}{2.8122} \\
\rowcolor{benchG}\cellcolor{white} & $c_{\rm final}^{\rm med}$ & 0.5509 & 1.2430 & 2.7978 & 1.4733 & \benchBestCell{benchG}{2.2986} & 4.6425 & 1.3444 & 2.2424 & 3.7171 & 0.8299 & 1.1448 & \benchBestCell{benchG}{2.2122} \\
\rowcolor{benchG}\cellcolor{white}\multirow{-4}{*}{FIT*~\benchRef{Zhang2024adaptive}} & SR (\%) & 100 & 100 & 100 & 100 & 100 & 100 & 100 & 100 & 100 & 100 & 100 & 95 \\[\benchGroupGap]
\hdashline
\rowcolor{benchH}\cellcolor{white} & $t_{\rm init}^{\rm med}$ (s) & \underline{0.0177} & \underline{0.0117} & \underline{0.0177} & \underline{0.0705} & \underline{0.1169} & \underline{0.3490} & \underline{0.0288} & \underline{0.0315} & \underline{0.0402} & \underline{0.0100} & \underline{0.0150} & \underline{0.0231} \\
\rowcolor{benchH}\cellcolor{white} & $c_{\rm init}^{\rm med}$ & \underline{1.2866} & \underline{2.1237} & \underline{3.4753} & \underline{1.5215} & \underline{2.4983} & \underline{5.2767} & \underline{1.8688} & \underline{2.7083} & \underline{3.9800} & \underline{1.1236} & \underline{1.5185} & \underline{2.5108} \\
\rowcolor{benchH}\cellcolor{white} & $c_{\rm final}^{\rm med}$ & \underline{0.4857} & \underline{0.6795} & \underline{2.3171} & \underline{1.3236} & \underline{1.8955} & \underline{3.5035} & \underline{0.9446} & \underline{1.7116} & \underline{2.6269} & \underline{0.7546} & \underline{0.9038} & \underline{2.0347} \\
\rowcolor{benchH}\cellcolor{white}\multirow{-4}{*}{FLIT* (ours)} & SR (\%) & 100 & 100 & 100 & 100 & 100 & 100 & 100 & 100 & 100 & 100 & 100 & 100 \\[\benchGroupGap]
\benchBodyRule
\multirow{3}{*}{\shortstack{Improvement vs.\\next best (\%)}} & $t_{\rm init}^{\rm med}$ & \benchPercentCell{12.81}{0} & \benchPercentCell{35.71}{0} & \benchPercentCell{45.71}{0} & \benchPercentCell{10.76}{0} & \benchPercentCell{27.71}{0} & \benchPercentCell{38.14}{0} & \benchPercentCell{33.64}{0} & \benchPercentCell{41.23}{0} & \benchPercentCell{59.68}{0} & \benchPercentCell{28.06}{0} & \benchPercentCell{72.73}{1} & \benchPercentCell{65.05}{0} \\
 & $c_{\rm init}^{\rm med}$ & \benchPercentCell{5.77}{0} & \benchPercentCell{16.39}{0} & \benchPercentCell{15.69}{0} & \benchPercentCell{12.46}{0} & \benchPercentCell{20.77}{0} & \benchPercentCell{28.62}{1} & \benchPercentCell{9.87}{0} & \benchPercentCell{16.34}{0} & \benchPercentCell{10.16}{0} & \benchPercentCell{8.55}{0} & \benchPercentCell{8.83}{0} & \benchPercentCell{10.72}{0} \\
 & $c_{\rm final}^{\rm med}$ & \benchPercentCell{6.85}{0} & \benchPercentCell{45.11}{1} & \benchPercentCell{10.48}{0} & \benchPercentCell{7.72}{0} & \benchPercentCell{17.54}{0} & \benchPercentCell{23.61}{0} & \benchPercentCell{24.33}{0} & \benchPercentCell{21.99}{0} & \benchPercentCell{28.23}{0} & \benchPercentCell{7.39}{0} & \benchPercentCell{20.71}{0} & \benchPercentCell{8.02}{0} \\
\bottomrule\end{tabular}}
\endgroup

\par\endgroup

\end{table*}

Repeated trials capture the variability inherent in sampling-based planning~\cite{moll2015benchmarking}. At time $t$, the success rate is the fraction of runs with a validated path. We take the median current best path cost over all 100 runs. Unsolved runs are assigned infinite time and cost. In Fig.~\ref{fig:sim}, the markers summarize the time and cost of the initial path, whereas the curves track how the median best cost changes as planning continues. Tab.~\ref{tab:bench} reports the median time to the initial path, the median initial path cost, and the median final path cost at the time limit for each task.

Each FLIT* run began with a fresh graph.
The controller computed its inputs from the sample records and current path of that run.
Planning time included observation, inference, and edge validation.
We checked every returned path for collision.

\begin{figure*}[!t]
\centering
\input{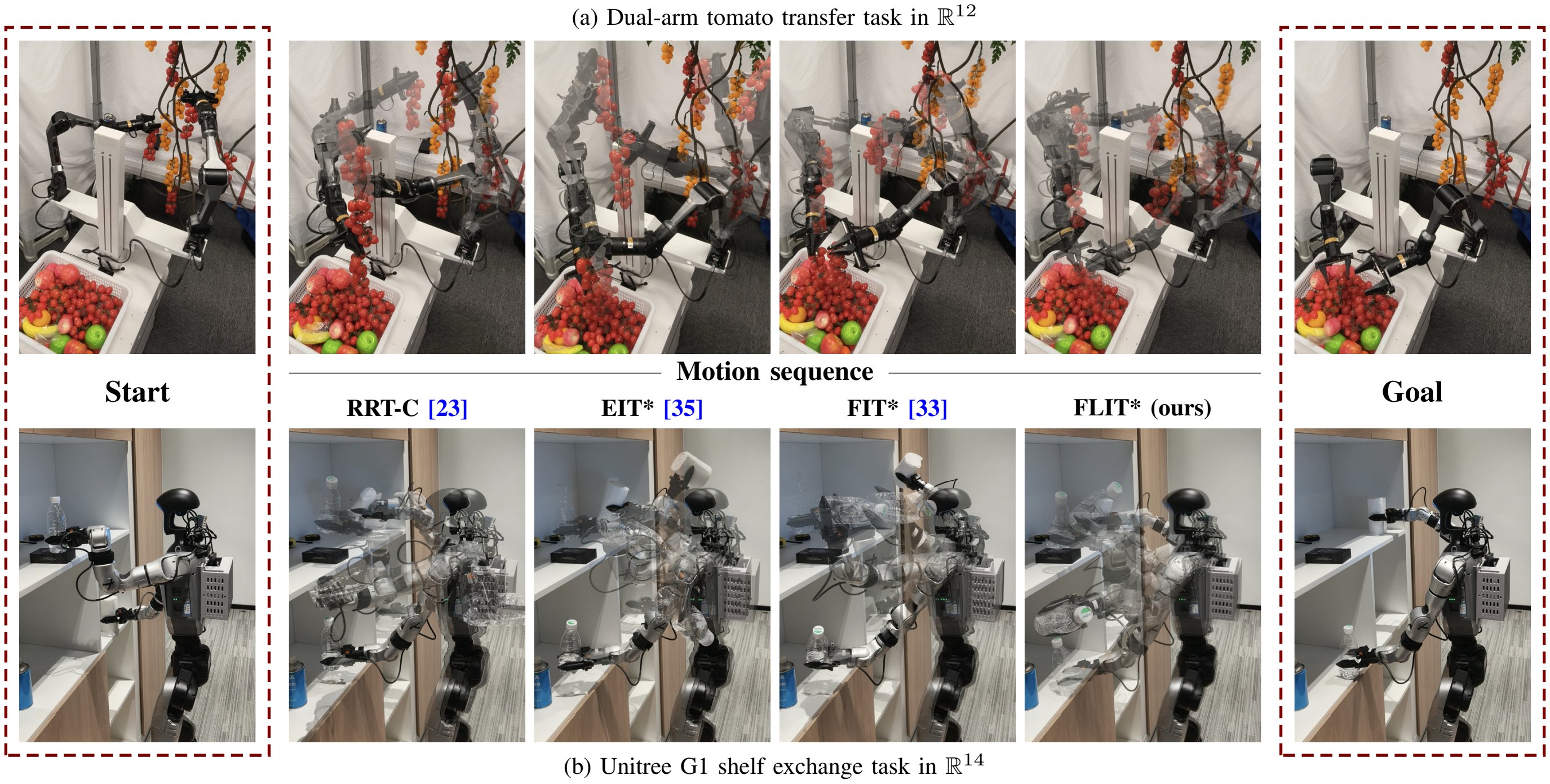}
\caption{Real-world manipulation tasks. (a), (b) Example motions for Dual-arm and Unitree G1. Dashed frames mark the start and goal poses. (c), (d) Success rates over 50 trials per planner and task. Each point gives the path cost of one successful trial.}\label{fig:real-world}
\end{figure*}

FLIT* achieved a 100\% success rate across all 12 simulated tasks, with the lowest median time to the initial path and the lowest median initial and final path costs (Tab.~\ref{tab:bench}). Relative to the best baseline for each comparison, the reductions ranged from 10.76 to 72.73\% for time to the initial path and from 6.85 to 45.11\% for final path cost. These rankings describe the observed medians. For example, the 99\% intervals for median time to the initial path overlap on the four-dimensional Narrow Passage task for FLIT* and FIT* (Fig.~\ref{fig:sim}(b)).
\looseness=-1\relax

The largest time savings arose in Goal Enclosure, where finding an initial path requires locating an opening in the enclosure around the goal. In the GE~--~$\mathbb{R}^{8}$ and GE~--~$\mathbb{R}^{16}$ scenarios, FLIT* reduced the median time to the initial path by 72.73\% and 65.05\%, respectively, relative to the fastest baseline (Fig.~\ref{fig:sim}(g) and~(k)). In both cases, FLIT* also achieved the lowest median path cost at the time limit.
\looseness=-1\relax

The results in Narrow Passage illustrate how the advantage of FLIT* evolves during refinement. In the NP~--~$\mathbb{R}^{8}$ scenario, several planners found a path in every run. FLIT* already achieved the lowest median cost at the first solution, improving on the next-best planner by 16.39\%. The gap in median path cost widened as the planners refined their initial paths (Fig.~\ref{fig:sim}(f)). At the 3.5~s time limit, the median path cost of FLIT* was 45.11\% lower than that of EIT*, the best baseline for this metric.
\looseness=-1\relax

In Dividing Walls scenario, each path must pass through a sequence of openings. FLIT* reduced the median time to the initial path by more than one third in all three dimensions. The reduction grew with dimension, while the median final cost remained below that of every other planner. In the DW~--~$\mathbb{R}^{16}$ scenario, FLIT* reduced the median time to the initial path by 59.68\% and the median final path cost by 28.23\% relative to the best baseline for each metric (Fig.~\ref{fig:sim}(i)).
\looseness=-1\relax

In the RR~--~$\mathbb{R}^{16}$ scenario, FLIT* also found shorter initial paths in less time, reducing the corresponding median cost and planning time by 28.62\% and 38.14\%, respectively (Fig.~\ref{fig:sim}(l)). This was the largest reduction in median initial path cost across the 12 tasks. FLIT* maintained its advantage in both initial and final path costs. At the 12~s time limit, the median path cost of FLIT* was 23.61\% lower than that of EIT*.

\Needspace{3\baselineskip}
Overall, FLIT* outperforms the other planners across all 12 simulated tasks, achieving the lowest median time to the initial path and the lowest median final path cost.

\subsection{Real-World Manipulation Experiments}

We tested FLIT* on two manipulation tasks with a dual-arm robot and a Unitree G1 humanoid robot.
We compared FLIT* with EIT* and FIT* over 50 trials per planner on each task. Fig.~\ref{fig:real-world}(a) and~(b) also show example motions from RRT-C. We report the success rate over all trials and the median path cost over successful trials. The path cost is computed by summing the Euclidean distances between successive joint configurations.

In the 12-DoF tomato transfer task, the dual-arm robot carried a cluster of tomatoes around a support column and lowered it into a basket (Fig.~\ref{fig:real-world}(a)). With a planning time limit of 5~s per trial, EIT* and FIT* achieved success rates of 28\% and 68\%, respectively. FLIT* achieved a success rate of 94\%, a relative improvement of 38.24\% over FIT*. Its median path cost was 21.24, compared with 23.22 for FIT* and 24.25 for EIT* (Fig.~\ref{fig:real-world}(c)).

In the 14-DoF shelf exchange task, the Unitree G1 humanoid robot simultaneously moved one object to the lower shelf with its left hand and another to the upper shelf with its right hand (Fig.~\ref{fig:real-world}(b)). With a planning time limit of 8~s per trial, FLIT* achieved a success rate of 64\%, compared with 38\% for both baselines. This represents a relative improvement of 68.42\%. The median path costs were 31.29 for FLIT*, 32.86 for FIT*, and 36.98 for EIT* (Fig.~\ref{fig:real-world}(d)).

On both tasks, FLIT* achieved the highest success rate and the lowest median path cost among successful trials.

\subsection{Discussion}\label{sec:discussion}

The results illustrate why batch size and neighbor count may need to respond differently to nearby obstacles.
Near a narrow passage, additional samples may help refine a path, while considering more neighbors may lead to unnecessary collision checks. At $G=0.1$ and $I=0.5$, a small increase in the local invalid ratio near $0.15$ raises the continuous batch output but lowers the neighbor multiplier (Tab.~\ref{tab:localslope-sign}).

If few path vertices lie in a narrow passage, a high invalid-sample ratio there may have little effect on the average computed by B-Net. K-Net observes the local ratio directly when expanding a vertex in the passage.

Each actor receives three observations regardless of the configuration space dimension. K-Net examines one neighborhood per query, whereas B-Net examines one per vertex along the current path. The cost of computing local observations for \mbox{B-Net} may therefore increase with the number of path vertices.

Overall, FLIT* draws on both valid and invalid samples to guide the search at two scales. Once a feasible path is available, B-Net adjusts the size of the next batch based on the average invalid-sample ratio along the current best path. For each neighbor query, K-Net uses the local ratio near the vertex being expanded to determine how many neighbors to consider.

\FloatBarrier
\raggedbottom
\Needspace{18\baselineskip}
\section{Conclusion}\label{sec:conclusion}
In this article, we proposed Fuzzy Learning Informed Trees (FLIT*),
a sampling-based planner that uses a duo-branch TSK fuzzy system
to adapt the batch size and neighbor count.
We trained the two actors with DDPG, discounting shared path-cost
rewards from each actor's decision time.
Under the stated assumptions, the best path cost converges
almost surely to the optimum.
With the proposed duo-branch fuzzy system, FLIT* achieved
the lowest median time to the initial path and the lowest median
final path cost across all 12 simulated tasks.
It also achieved the highest success rate on both real-world
manipulation tasks.

In the future, we plan to integrate FLIT* into OMPL~2.0~\cite{guo2026ompl},
making it available to the broader motion planning community.
Moreover, further experiments across a broader range of real-world
motion planning tasks could demonstrate the potential of FLIT* in practical
robotic applications.

\IEEEtriggercmd{\newpage\setlength{\itemsep}{0.85pt}}

\begingroup
\AddToHook{cmd/thebibliography/after}{%
  \pretolerance=-1\relax
  \tolerance=1050\relax
  \emergencystretch=1em\relax
  \interlinepenalty=10000\relax
  \setlength{\itemsep}{0pt}
  \setlength{\rightskip}{0pt plus 0.9em}%
  \setlength{\parfillskip}{0pt plus 0.4\linewidth}%
}
\bibliographystyle{IEEEtran}
\bibliography{reference,sections/references}
\endgroup
\end{document}